\documentclass[10pt,twocolumn,letterpaper]{article}

\usepackage{cvpr}
\usepackage[T1]{fontenc}
\usepackage{microtype}

\definecolor{cvprblue}{rgb}{0.21,0.49,0.74}
\usepackage[pagebackref,breaklinks,colorlinks,allcolors=cvprblue]{hyperref}

\def\confName{CVPR}
\def\confYear{2027}

\newcommand{\method}{\textsc{GoForward}\xspace}
\newcommand{\obsrad}{\textsc{ObsRec}}
\newcommand{\gthreeh}{\textsc{GeoHead}}

\title{\method: \textbf{G}eometry- and \textbf{O}bservation-Grounded Feed-\textbf{Forward}\\4D Gaussian Reconstruction for Autonomous Driving}

\author{Rui Yang$^{1}$\quad Peng Sun$^{3}$\quad Pei Liu$^{1}$\quad Lang Zhang$^{3\dagger}$\quad \\
Mingyue Feng $^{3}$\quad Yaonong Wang$^{3}$\quad Jun Ma$^{1,2\ddagger}$\\
$^{1}$The Hong Kong University of Science and Technology (Guangzhou) \\ $^{2}$The Hong Kong University of Science and Technology \quad $^{3}$Leapmotor.\\
{\tt\small ryang253@connect.ust.hk, jun.ma@ust.hk}
}

\DeclareRobustCommand{\revisionblue}[1]{\textcolor{black}{#1}}

\newif\ifwithsupplement
\withsupplementtrue

\begin{document}

\twocolumn[{%
\renewcommand\twocolumn[1][]{#1}%
\maketitle
\begin{center}
    \centering
    \captionsetup{type=figure}
    \vspace{-3em} % 可微调标题与图之间的间距（如果觉得太挤可改为 -0.5em 或删掉）
    \includegraphics[width=0.99\textwidth]{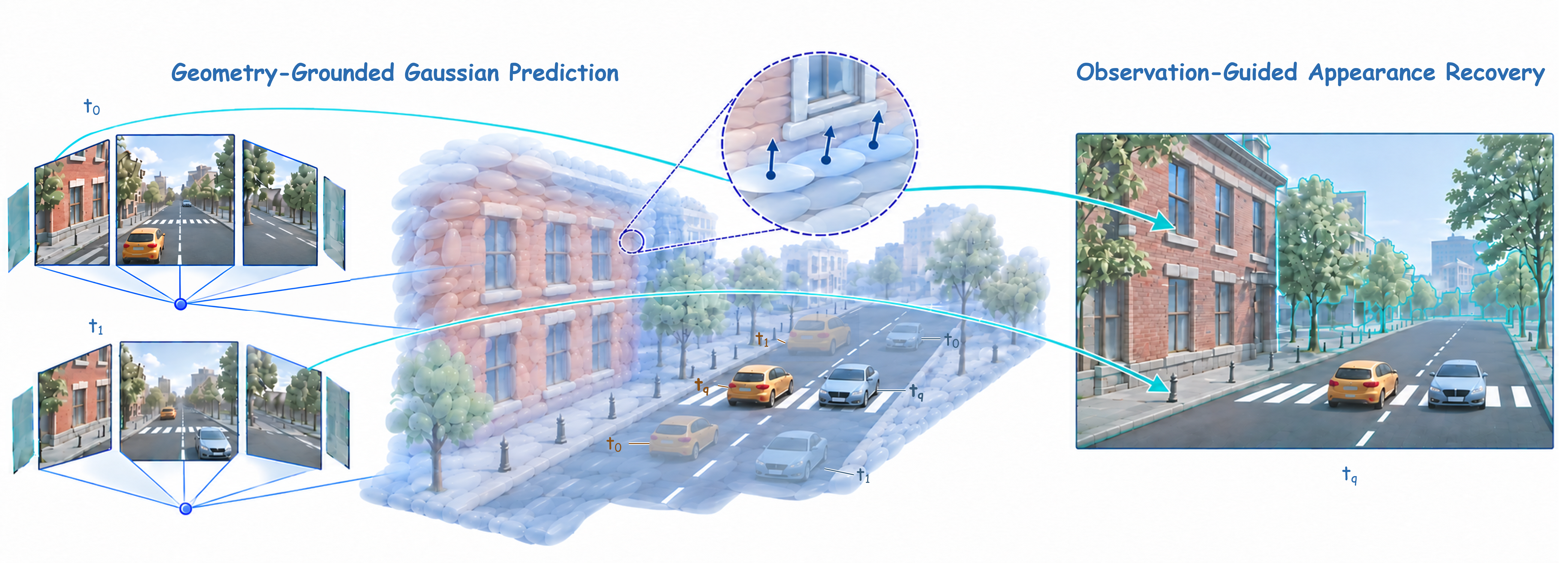}
    \vspace{-1em} % 可微调图与Caption之间的间距
    \captionof{figure}{\textbf{Conceptual overview of \method{}.} Given multi-view context frames at $t_0$ and $t_1$, \textbf{(Left)} \textit{Geometry-Grounded Gaussian Prediction} anchors primitives to local surface geometry to construct a coherent 4D scene scaffold, while \textbf{(Right)} \textit{Observation-Guided Appearance Recovery} selectively reuses geometrically verified source observations to restore high-frequency visual details.}
    \label{fig:teaser}
    \vspace{0.8em} % 可微调Caption与下方Abstract之间的间距
\end{center}%
}]
\let\thefootnote\relax\footnotetext{$^\dagger$Project leader. $^\ddagger$Corresponding author.}

\begin{abstract}
Feed-forward 4D Gaussian Splatting (4DGS) enables scalable driving-scene reconstruction, yet synthesizing high-fidelity novel views remains challenging as unconstrained attribute regression and low-dimensional appearance compression often lead to incoherent surface coverage and blurred high-frequency details. We present \method{}, a feed-forward framework that couples geometry-grounded Gaussian prediction with query-time source observation reuse for photorealistic novel-view synthesis. Leveraging depth priors from a 3D foundation model, our Geometry-Grounded Gaussian Head (\gthreeh) anchors primitive orientation, scale, and opacity residuals to local surface geometry and projection scales to construct a structurally coherent base scene. Building on this geometric scaffold, our Observation-Guided Appearance Recovery module (\obsrad) selectively replaces source contributions at observed endpoints and applies gated residual blending at novel views, retaining the base rendering where correspondences are unreliable. Extensive experiments on nuScenes and Waymo demonstrate that \method{} achieves state-of-the-art feed-forward performance in both scene reconstruction and novel-view synthesis, while exhibiting strong zero-shot cross-dataset generalization.
\end{abstract}

\section{Introduction}
% Synthesizing photorealistic novel views across space and time from real driving logs is fundamental for autonomous driving simulation and world models.
% Recently, 3D Gaussian Splatting (3DGS)~\cite{kerbl2023} has emerged as a compelling scene representation due to its explicit geometry and real-time rendering speed.
% To bypass the costly per-sequence training of optimization-based approaches, recent feed-forward frameworks directly predict 4D Gaussian primitives in a single forward pass~\cite{mvsplat,drivingforward,recondrive}.
% However, achieving high-fidelity novel-view synthesis (NVS) in complex driving environments remains highly challenging under sparse surround-view coverage, large viewpoint shifts, and rapid multi-object motion.

Reconstructing dynamic driving scenes from real-world logs to synthesize photorealistic novel views across space and time is fundamental for autonomous driving simulation and world models.
With its explicit geometry and real-time rendering speed, 3D Gaussian Splatting (3DGS)~\cite{kerbl2023} has become a leading representation for this task. However, conventional pipelines~\cite{streetgaussians,omnire} rely on costly per-sequence optimization, limiting their scalability across massive driving datasets.
To overcome this bottleneck, recent feed-forward frameworks~\cite{mvsplat,drivingforward,recondrive} bypass test-time training by directly predicting 4D Gaussian primitives from multi-view inputs in a single forward pass.
Yet, without iterative per-scene refinement, achieving high-fidelity scene reconstruction and novel-view synthesis (NVS) in complex street environments remains highly challenging. Under sparse surround-view coverage, large viewpoint shifts, and rapid object motion, single-pass predictions often struggle to preserve coherent geometry and sharp visual details.

Recent works have improved feed-forward driving reconstruction by introducing geometric priors from 3D foundation models such as DUSt3R~\cite{dust3r} and VGGT~\cite{vggt,omega}, along with self-supervised scene flow~\cite{storm}, pose-free refinement~\cite{dggt}, and static--dynamic decomposition~\cite{recondrive}.
Despite this progress, rendering quality across both input and novel views remains limited by two closely related problems.
First, in terms of \emph{geometry}, while foundation-model depths provide reliable 3D centers for Gaussians, predicting their remaining shape and opacity attributes without surface constraints often leads to misaligned primitives and uneven surface coverage across views.
Second, in terms of \emph{appearance}, compressing rich street textures entirely into low-dimensional Gaussian parameters creates an information bottleneck that smooths out high-frequency details.
At the same time, simply warping source images to the target view is highly sensitive to depth errors, occlusions, and moving objects, which easily introduces ghosting and tearing artifacts.

To address these challenges, we present \method{}, a \textbf{G}eometry- and \textbf{O}bservation-grounded feed-\textbf{Forward} framework for high-fidelity 4D driving-scene reconstruction and novel-view synthesis (Fig.~\ref{fig:teaser}).
Our key insight is that instead of forcing low-dimensional Gaussian parameters to store all fine visual details, feed-forward reconstruction should combine a \emph{well-structured geometric scaffold} with \emph{selective source-image reuse}.
Specifically, we first use geometric priors to align Gaussians with local scene surfaces, forming a coherent 4D base scene.
When rendering a target view, this base scene not only produces a clean initial prediction, but also provides reliable depth and visibility cues to verify cross-view consistency.
Guided by these cues, our framework directly reuses sharp textures from the input views in verified static regions while safely falling back to the base rendering in occluded or dynamic areas.
Built upon a frozen VGGT-$\Omega$ backbone~\cite{omega}, \method{} implements this design through two complementary modules: a Geometry-Grounded Gaussian Head (\gthreeh{}) and a parameter-free Observation-Guided Appearance Recovery module (\obsrad{}).
Our main contributions are summarized as follows:
\begin{itemize}
\item We propose \method{}, a feed-forward 4DGS framework that bridges geometry-grounded surface scaffolding with query-time observation reuse for high-fidelity novel-view synthesis.
\item We design \gthreeh{} to anchor Gaussian attributes to local surface frames and pixel footprints, ensuring uniform surface coverage and consistent 4D geometry across viewpoints.
\item We introduce \obsrad{}, a parameter-free module that uses rendered depth and visibility cues to selectively blend valid source textures into target views, recovering sharp high-frequency details without motion ghosting at only 13.7\,ms overhead.
\item We validate \method{} extensively on nuScenes and Waymo, achieving state-of-the-art feed-forward performance in both scene reconstruction and novel-view synthesis alongside strong zero-shot generalization.
% We validate \method{} extensively on nuScenes and Waymo, achieving state-of-the-art feed-forward rendering quality with up to 1.72\,dB novel-view PSNR gains and strong zero-shot cross-dataset generalization.
\end{itemize}

\begin{figure*}[t]
\centering
\includegraphics[width=\textwidth]{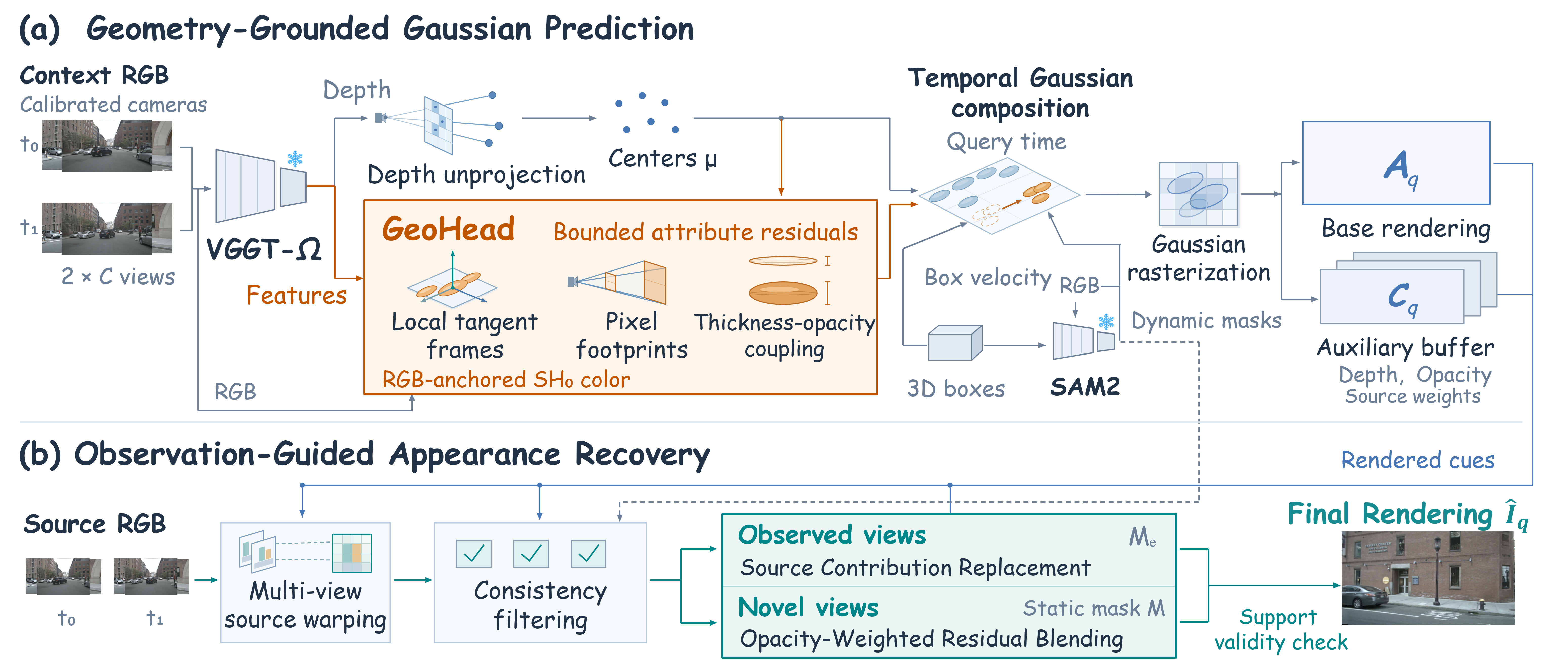}
\caption{\textbf{Overview of \method{}.} \textbf{(a) \gthreeh{}} predicts bounded Gaussian attribute residuals around depth-derived geometric priors from a frozen VGGT-$\Omega$ backbone. The resulting 4D primitives are composed at the query timestamp and rasterized to produce a base rendering alongside geometric and visibility cues. \textbf{(b) \obsrad{}} warps source images to the query view and validates cross-view consistency using these rendered cues. It replaces unreliable contributions at observed views and applies gated residual blending at novel views, while preserving the base rendering in occluded or unsupported regions.}
\label{fig:method}
\vspace{-0.3cm}
\end{figure*}

\section{Related Work}

\paragraph{Driving-Scene Reconstruction and Simulation.}
Reconstructing dynamic urban environments from driving data provides a critical visual foundation for autonomous driving simulation and world models.
Optimization-based methods achieve high-fidelity replay by decomposing scenes into static backgrounds and tracked dynamic actors~\cite{streetgaussians}, or by organizing heterogeneous agents within a unified scene graph~\cite{omnire}.
However, costly per-scene optimization limits their scalability across massive driving datasets.
To improve scalability, recent feed-forward frameworks predict 4D Gaussian scenes directly from multi-view inputs.
For instance, DrivingForward~\cite{drivingforward} regresses Gaussians from flexible surround-view cameras, while STORM~\cite{storm} aggregates temporal primitives via self-supervised scene flow.
Furthermore, DGGT~\cite{dggt} extends feed-forward reconstruction to unposed sequences with learned rendering refinement, and ReconDrive~\cite{recondrive} adapts geometric foundation priors to calibrated driving scenes via decoupled prediction heads and static--dynamic composition.
Despite this progress, existing feed-forward pipelines typically regress primitive shape and opacity without explicit surface references.
Moreover, they capture scene appearance mainly through compressed Gaussian attributes or learned refinement networks.
Consequently, maintaining coherent surface structure and sharp visual details remains challenging.
To address this, \method{} couples geometry-grounded attribute parameterization with \revisionblue{observability-conditioned} source \revisionblue{appearance} \revisionblue{reuse} at query time.

\paragraph{Geometric Priors for Gaussian Splatting.}
Geometric priors play a central role in resolving multi-view ambiguity in 3D Gaussian reconstruction.
Early generalizable methods such as MVSplat~\cite{mvsplat} build multi-view cost volumes to localize Gaussian centers, whereas recent works leverage transferable priors from 3D foundation models~\cite{dust3r,vggt,omega}.
% In autonomous driving, GeoForward~\cite{geoforward} further incorporates sparse LiDAR to initialize cross-view correspondences and conditions Gaussian prediction on geometric features such as depth and normals.
However, these feed-forward approaches mainly use geometry as an implicit feature condition, while still regressing primitive shape and opacity in an unconstrained parameter space.
Conversely, surface-aligned representations enforce explicit geometric structure.
For example, SuGaR~\cite{sugar} regularizes Gaussians toward surfaces and binds them to extracted meshes, while 2DGS~\cite{huang2024} adopts planar disks with specialized 2D splatting.
Yet, such representations typically require costly per-scene optimization or custom rasterizers.
Our Geometry-Grounded Gaussian Head (\gthreeh) bridges these two paradigms in a feed-forward manner.
Using foundation-model depth to localize Gaussian centers, it predicts orientation, scale, and opacity residuals relative to local surface frames and pixel footprints, yielding a surface-structured 3DGS representation fully compatible with standard rasterization.

\paragraph{Source-Guided Rendering and Appearance Recovery.}
Encoding complex scenes solely into primitive parameters often creates an information bottleneck.
To mitigate this, image-based rendering (IBR) synthesizes target views by directly aggregating source observations across static~\cite{ibrnet} or dynamic~\cite{dynibar} scenes.
Recently, hybrid methods have integrated source-image cues into Gaussian splatting.
For example, IBGS~\cite{ibgs} predicts learned color residuals from projected source views, while GADA~\cite{gada} employs geometry-aware deformable offsets with confidence weighting to handle spatial misalignments.
Although effective in static or per-scene optimized settings, such learned aggregation and deformable refinement modules face challenges in feed-forward driving reconstruction.
Specifically, they remain vulnerable to depth inaccuracies, rapid multi-object motion, and cross-camera exposure shifts, while also incurring extra parameter and inference overhead.
To avoid these pitfalls, we propose \obsrad, a parameter-free, observability-conditioned appearance recovery module tailored for 4D driving scenes. Without relying on learned refinement networks, \obsrad{} leverages rendered geometry and visibility cues to validate cross-view consistency and selectively inject reliable source details at query time.

\section{Problem Formulation}
\label{sec:problem_formulation}

We address feed-forward 4D driving scene reconstruction and novel-view synthesis without per-scene optimization.
Following standard practice~\cite{recondrive}, we formulate reconstruction over local temporal segments bounded by two sparse context timestamps, $t_0$ and $t_1$.
At the boundary timestamps $t \in \{t_0, t_1\}$, the model takes three context inputs:
(1) multi-view RGB images $\mathcal{I} = \{I_{t,c} \in \mathbb{R}^{H\times W\times 3}\}_{t\in\{t_0, t_1\}, c=1}^{C}$ captured by $C$ surround-view cameras,
(2) calibrated camera intrinsics and extrinsics aligned to the reference ego-vehicle frame at $t_0$, denoted collectively as $\mathcal{P}$, and
(3) 3D bounding boxes $\mathcal{B} = \{\mathcal{B}_t\}_{t\in\{t_0, t_1\}}$ representing dynamic traffic participants.

Given the context observations $(\mathcal{I}, \mathcal{P}, \mathcal{B})$, our goal is to synthesize novel views at any arbitrary query $q = (P_q, K_q, t_q)$ within the temporal interval $t_q \in [t_0, t_1]$, where $P_q \in \mathrm{SE}(3)$ and $K_q \in \mathbb{R}^{3\times 3}$ denote the target camera pose and intrinsics.
Formally, we aim to learn a feed-forward mapping $\Phi$:
\begin{equation}
% \vspace{-0.25cm}
\widehat{I}_q = \Phi(\mathcal{I}, \mathcal{P}, \mathcal{B}, q),
\vspace{-0.15cm}
\end{equation}
which renders a high-fidelity RGB image $\widehat{I}_q \in \mathbb{R}^{H\times W\times 3}$ that closely approximates the ground-truth observation $I_q$.

We realize the mapping $\Phi$ by lifting the sparse context views into explicit 4D Gaussian primitives and rendering them at the target query $q$.
Under sparse driving observations and large viewpoint shifts, learning $\Phi$ requires addressing two fundamental challenges:
(1) inferring well-structured 3D geometry \revisionblue{with consistent surface coverage} across views, and
(2) preserving fine-grained visual details beyond the capacity of low-dimensional Gaussian parameters.

\section{Method}

As illustrated in Fig.~\ref{fig:method}, \method{} realizes the feed-forward mapping $\Phi$ by coupling a Geometry-Grounded Gaussian Head (\gthreeh{}) with Observation-Guided Appearance Recovery (\obsrad{}). Specifically, \gthreeh{} anchors 3D Gaussian attributes to local surface priors (Sec.~\ref{sec:geometry_grounded_gaussian}), followed by temporal Gaussian composition to rasterize a base canvas and geometric and visibility cues at query time $t_q$ (Sec.~\ref{sec:4d_generation}). Guided by these buffers, \obsrad{} then bypasses the primitive bottleneck by selectively restoring high-frequency details from verified source views (Sec.~\ref{sec:obsrad}).

\subsection{Geometry-Grounded Gaussian Prediction}
\label{sec:geometry_grounded_gaussian}

Given the $2C$ multi-view context images across $t_0$ and $t_1$, we lift each pixel $\mathbf{u} = (u, v)^\top$ into a 3D Gaussian primitive parameterized by its center $\boldsymbol{\mu} \in \mathbb{R}^3$, rotation $\mathbf{R} \in \mathrm{SO}(3)$, scale $\mathbf{s} \in \mathbb{R}_{>0}^3$, opacity $\alpha \in [0, 1]$, and spherical harmonic (SH) color $\mathbf{c}$.

\paragraph{Backbone and Center Localization.}
We employ a frozen VGGT-$\Omega$ backbone~\cite{omega} to extract dense visual features and a metric-calibrated depth map $D_c$ for each context view $c$ \textcolor{black}{(see Appendix~\ref{app:exp_setup} for scale calibration)}.
Each pixel $\mathbf{u}$ is unprojected via the camera intrinsics $K_c \in \mathbb{R}^{3\times 3}$ to obtain its 3D center $\boldsymbol{\mu}_c(\mathbf{u}) = D_c(\mathbf{u}) K_c^{-1} [u, v, 1]^\top$, which is subsequently transformed into the reference ego-vehicle frame using calibrated extrinsics.

\paragraph{Geometry-Grounded Gaussian Head (\gthreeh{}).}
Directly regressing the remaining attributes $(\mathbf{R}_c, \mathbf{s}_c, \alpha_c, \mathbf{c}_c)$ from image features in an unconstrained space often leads to ill-conditioned primitive shapes and uneven surface coverage across depths. To ensure well-regularized geometry, \gthreeh{} instead predicts bounded attribute residuals around analytical geometric priors derived from $D_c$:

\begin{itemize}
\item \textbf{Rotation:} Since driving-scene surfaces (e.g., roads and vehicles) are locally piecewise smooth, we avoid unconstrained rotation regression. Instead, we construct a local orthogonal tangent frame $\mathbf{R}_{\mathrm{ref}}(\mathbf{u}) \in \mathrm{SO}(3)$ from the spatial gradients of the unprojected surface $\boldsymbol{\mu}_c(\mathbf{u})$, aligning two axes with the local tangent plane and the third with the surface normal. The network predicts a bounded residual rotation $\Delta\mathbf{R} \in \mathrm{SO}(3)$ to form $\mathbf{R}_c = \mathbf{R}_{\mathrm{ref}}(\mathbf{u})\Delta\mathbf{R}$.

\item \textbf{Scale:} Under perspective projection, a pixel at depth $D_c$ spans a physical footprint of $(D_c / f_x, D_c / f_y)$ given focal lengths $f_x, f_y$. To maintain uniform surface coverage across depths while keeping Gaussians flat along the surface, we tie the tangential scales $(s_x, s_y)$ to the projected pixel footprint and constrain the normal scale $s_n$:
\begin{align}
s_x &= \kappa \frac{D_c}{f_x}\exp(\delta_x),
\qquad
s_y = \kappa \frac{D_c}{f_y}\exp(\delta_y),\\
s_n &= \eta\min(s_x, s_y)\exp(\delta_n),
\end{align}
where $\kappa, \eta > 0$ are constants and $(\delta_x, \delta_y, \delta_n)$ are bounded log-scale residuals, forming $\mathbf{s}_c = (s_x, s_y, s_n)^\top$.

\item \textbf{Opacity and Color:} Regressing opacity independently of the normal scale $s_n$ overlooks the physical link between primitive thickness and light attenuation. Inspired by optical thickness in volume rendering, we predict an attenuation coefficient $\sigma = \sigma_0\exp(\delta_\sigma)$ with reference $\sigma_0 > 0$ and couple the opacity $\alpha_c$ with the normal thickness $2s_n$:
\begin{equation}
\alpha_c = 1 - \exp(-2\sigma s_n).
\end{equation}
For color $\mathbf{c}_c$, we anchor the degree-zero SH coefficients to the normalized input pixel RGB and add bounded learned residuals.
\end{itemize}

\subsection{Temporal Gaussian Composition and Base Rendering}
\label{sec:4d_generation}

To model 4D scene dynamics across $[t_0, t_1]$, we decouple moving foreground objects from the static background following ReconDrive~\cite{recondrive}.
Specifically, we prompt SAM2~\cite{sam2} with the 3D bounding boxes $\mathcal{B}$ to segment dynamic instances at $t_0$ and $t_1$, and compute each instance's 3D displacement $\Delta \mathbf{p}_i$ in the $t_0$ reference frame.
We then assign a constant translational velocity $\mathbf{v}_i = \Delta \mathbf{p}_i / (t_1 - t_0)$ to dynamic primitives and $\mathbf{v}_i = \mathbf{0}$ to static background primitives.
Each Gaussian center is propagated from its source timestamp $t_i \in \{t_0, t_1\}$ to the query time $t_q \in [t_0, t_1]$ via:
\begin{equation}
\boldsymbol{\mu}_i(t_q) = \boldsymbol{\mu}_i(t_i) + \mathbf{v}_i \cdot (t_q - t_i).
\end{equation}

We then rasterize the composed 4D Gaussians at query $q = (P_q, K_q, t_q)$ to produce a base rendering $A_q \in \mathbb{R}^{H\times W\times 3}$ via multi-camera routing, source-conditioned SH appearance refinement, and coverage-aware compositing \textcolor{black}{(see Appendix~\ref{app:exp_setup})}. Alongside $A_q$, the rasterizer outputs an auxiliary buffer $\mathcal{C}_q$ containing the rendered depth, total accumulated opacity, and the opacity $w\in[0,1]$ accumulated from the primary routed source views.
When the query $q$ coincides with an observed source camera, $\mathcal{C}_q$ also records the accumulated blending weight $a\in[0,1]$ and partial RGB contribution $B\in\mathbb{R}^{H\times W\times3}$ of the Gaussians originating from that camera.

\subsection{Observation-Guided Appearance Recovery}
\label{sec:obsrad}

\begin{figure}[t]
\centering
\includegraphics[width=0.975\linewidth]{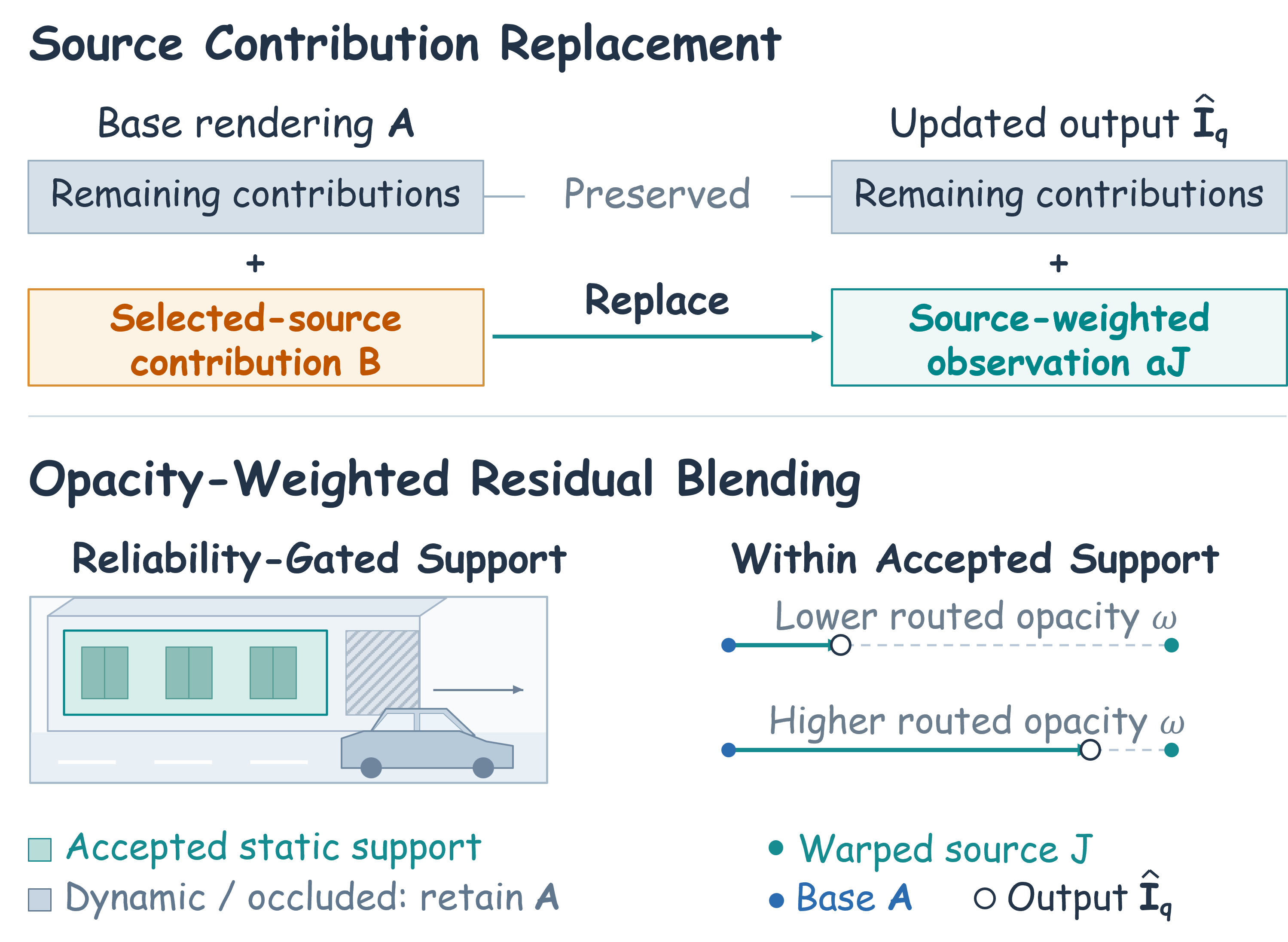}
\caption{\textbf{Observation-Guided Refinement.} \textbf{Top:} When querying an observed source view, the matched-source contribution $B$ in the base rendering $A$ is directly replaced with the weighted observation $aJ$ within the valid mask $M_e$. \textbf{Bottom:} For a novel view or timestamp, verified static regions ($M=1$) blend $A$ toward the warped source $J$ according to the routed opacity $w$, whereas dynamic or occluded regions ($M=0$) retain $A$.}
\label{fig:obsrec_mech}
\vspace{-0.2cm}
\end{figure}

While the base rendering $A_q$ (denoted as $A$ below) provides coherent scene structure, compressing complex appearance into low-dimensional Gaussian parameters inevitably smooths out high-frequency textures.
To overcome this bottleneck, \obsrad{} selectively injects raw source observations into $A$ by adapting to observed context views and novel views under geometric and photometric consistency checks (Fig.~\ref{fig:obsrec_mech}).

\paragraph{Multi-View Source Warping and Consistency Filtering.}
Using the rendered depth in $\mathcal{C}_q$, we unproject each target pixel into 3D space and reproject it onto the primary visible source camera at each context timestamp $t_k \in \{t_0, t_1\}$ to bilinearly sample warped source views $J_0$ and $J_1$ \textcolor{black}{(Appendix~\ref{app:exp_setup})}.
For each warped view $J_k$, a binary visibility mask $v_k \in \{0, 1\}$ filters out pixels failing boundary, opacity, or depth-occlusion checks.
At normalized query time $s = (t_q - t_0)/(t_1 - t_0)$, valid warped views are fused into a composite source observation $J$:
\begin{equation}
J = \frac{(1-s)v_0 J_0 + s v_1 J_1}{(1-s)v_0 + s v_1}, \quad \text{where } (1-s)v_0 + s v_1 > 0,
\label{eq:chart}
\end{equation}
which simplifies to $J_0$ or $J_1$ at the context timestamps ($s \in \{0, 1\}$) and defaults to $A$ when neither view is valid.
Because raw warping is prone to ghosting from moving objects or cross-view illumination shifts, we further construct a binary static consistency mask $M \in \{0, 1\}$ from $v_k$ by enforcing photometric and gradient consistency between $J_0$ and $J_1$ whenever $v_0 = v_1 = 1$, and masking out projected, dilated dynamic regions.

\paragraph{Source Contribution Replacement at Observed Views.}
When a query matches the pose and timestamp of an observed context camera, $A$ still blends Gaussians originating from that matched camera (which contribute partial RGB $B$ with accumulated weight $a$) together with Gaussians from overlapping views.
Moreover, because foreground objects undergo no temporal motion relative to the matched view at $t_k$, we form an observed-view validity mask $M_e \in \{0, 1\}$ that retains both static pixels in $M$ and valid same-time dynamic pixels.
Rather than overwriting $A$ entirely, we selectively replace only the matched camera's Gaussian contribution:
\begin{equation}
\widehat{I}_e = A + M_e \odot (aJ - B).
\label{eq:proposal}
\end{equation}
Subtracting $B$ and injecting $aJ$ restores exact source details with dynamic foregrounds while preserving complementary Gaussian contributions from adjacent views.

\paragraph{Opacity-Weighted Residual Blending at Novel Views.}
At intermediate timestamps or novel camera poses, no single context frame directly observes the target view, and moving objects cannot be directly warped across time.
We therefore refine $A$ strictly within the verified static mask $M$ via opacity-weighted residual blending:
\begin{equation}
\widehat{I} = A + M \odot w(J - A),
\label{eq:temporal}
\end{equation}
where $w \in [0, 1]$ is the routed-source opacity from $\mathcal{C}_q$.
Here, $M \odot w$ serves as a parameter-free confidence gate: consistent static regions smoothly blend $A$ toward the warped observation $J$, whereas dynamic or occluded regions ($M = 0$) fall back to the 4D Gaussian base rendering $A$ \textcolor{black}{(with an optional high-pass residual variant detailed in Appendix~\ref{app:exp_operators})}.
Neither mode introduces trainable parameters or alters the underlying 4D scene geometry.

\section{Experiments}
\label{sec:experiments}
We evaluate \method{} on large-scale autonomous driving benchmarks across scene reconstruction and temporal novel-view synthesis. Beyond benchmarking rendering fidelity and efficiency against state-of-the-art methods, we conduct extensive ablations to dissect how \gthreeh{} enforces spatiotemporal geometric coherence and how \obsrad{} restores sharp appearance details while suppressing dynamic and occlusion artifacts.

\subsection{Experimental Setup}
\label{sec:setup}

% \paragraph{Datasets.}
% We evaluate \method{} on the nuScenes~\cite{nuscenes} and Waymo Open~\cite{waymo} datasets, which capture complex urban scenes across diverse weather, lighting, and traffic conditions. On nuScenes ($12\,\text{Hz}$), each reconstruction window spans two context endpoints separated by $0.5\,\text{s}$ (6 frames apart) across all $C=6$ surround-view cameras; we evaluate 3,210 observed endpoint queries for visual scene reconstruction and 16,050 withheld intermediate queries across 535 segments in 14 validation scenes for temporal novel-view synthesis (NVS) at a resolution of $280\times518$. On Waymo ($10\,\text{Hz}$), we evaluate across all 202 official validation sequences using contiguous 6-frame windows ($0.5\,\text{s}$ span, 5 frames apart) across $C=5$ cameras at $288\times512$ resolution. Notably, to rigorously test cross-domain and cross-rig generalization, our Waymo evaluation is conducted in a \emph{zero-shot} manner by directly transferring the nuScenes-trained checkpoint ($6\rightarrow5$ cameras) without Waymo fine-tuning. Additional dataset and implementation details are provided in Appendix~\ref{app:exp_setup}.
\paragraph{Datasets.}
We evaluate \method{} on the nuScenes~\cite{nuscenes} and Waymo Open~\cite{waymo} datasets, which capture complex driving scenes across diverse weather, lighting, and traffic conditions. For both benchmarks, each reconstruction segment spans $0.5\,\text{s}$ between two context endpoints, where context frames evaluate visual scene reconstruction and withheld intermediate frames evaluate temporal novel-view synthesis (NVS). On nuScenes ($12\,\text{Hz}$, $C=6$ cameras), we train on the official training split and evaluate on 14 validation scenes (6 frames apart). On Waymo ($10\,\text{Hz}$, $C=5$ cameras), we evaluate across all 202 validation sequences (5 frames apart). Notably, to assess cross-domain and cross-rig generalization, we evaluate on Waymo in a \emph{zero-shot} manner by directly transferring our nuScenes-trained checkpoint ($6\rightarrow5$ cameras) without Waymo fine-tuning. Detailed query counts and resolution settings are provided
in Appendix~\ref{app:datasets_eval}.

% \paragraph{Baselines.}
% We compare \method{} against two categories of methods: (1) \textit{Per-scene optimization methods}, including Street Gaussians~\cite{streetgaussians}, PVG~\cite{pvg}, DeformableGS~\cite{deformablegs}, and OmniRe~\cite{omnire}, which require costly per-sequence training; and (2) \textit{Feed-forward reconstruction methods}, including DrivingForward~\cite{drivingforward}, STORM~\cite{storm}, DGGT~\cite{dggt}, StreetForward~\cite{streetforward}, and ReconDrive~\cite{recondrive}. 

% \paragraph{Evaluation Metrics.}
% We assess rendering fidelity on both visual scene reconstruction (observed endpoints) and temporal novel-view synthesis (withheld intermediate timestamps) using Peak Signal-to-Noise Ratio (PSNR), Structural Similarity Index (SSIM), and VGG-based Learned Perceptual Image Patch Similarity (LPIPS)~\cite{lpips}. Metrics are averaged within each scene and then macro-averaged across all scenes. On Waymo, we report both the full 5-camera rig and the standard 3-camera front rig (\texttt{FRONT}, \texttt{FRONT\_LEFT}, \texttt{FRONT\_RIGHT}). To explicitly quantify the safety and reliability of appearance transport in ablation studies, we also report accepted support coverage (\text{Cov.\%}) and the view-degradation rate $R_\tau$, defined as the percentage of intermediate queries whose PSNR drops by more than $\tau$\,dB relative to the base rendering.、

\paragraph{Baselines.}
We compare \method{} against representative per-scene optimization methods, including Street Gaussians~\cite{streetgaussians}, PVG~\cite{pvg}, DeformableGS~\cite{deformablegs}, and OmniRe~\cite{omnire}, as well as recent feed-forward reconstruction methods, including DrivingForward~\cite{drivingforward}, STORM~\cite{storm}, DGGT~\cite{dggt}, StreetForward~\cite{streetforward}, and ReconDrive~\cite{recondrive}.

\paragraph{Evaluation Metrics.}
We evaluate scene reconstruction and novel-view synthesis using Peak Signal-to-Noise Ratio (PSNR), Structural Similarity Index (SSIM), and VGG-based Learned Perceptual Image Patch Similarity (LPIPS)~\cite{lpips}, macro-averaged across scenes. To further quantify the reliability of observation-guided refinement in our ablations, we report the \emph{consistency mask coverage} (percentage of verified static pixels with $M=1$) and the \emph{view-degradation rate} $R_\tau$, defined as the percentage of intermediate queries whose PSNR drops by more than $\tau$\,dB relative to the base rendering $A$.

\begin{table*}[t]
\centering
% \caption{Quantitative comparison on the nuScenes and Waymo benchmarks. Among feed-forward methods, the best results are in \textbf{bold} and the second-best are \underline{underlined}. $^\dagger$Evaluated via zero-shot transfer from nuScenes ($6\rightarrow5$ cameras) without Waymo fine-tuning.}
\caption{Quantitative comparison of scene reconstruction and novel-view synthesis on the nuScenes and Waymo benchmarks. Among feed-forward methods, the best results are in \textbf{bold} and the second-best are \underline{underlined}. $^\dagger$Evaluated via zero-shot transfer from nuScenes ($6\rightarrow5$ cameras) without Waymo fine-tuning.}
\label{tab:nvs}
\scriptsize
\setlength{\tabcolsep}{2.5pt}
\begin{tabular}{@{}lrrrrrr@{\hspace{12pt}}lrrrrrr@{}}
\toprule
\multicolumn{7}{c}{\textbf{nuScenes}} & \multicolumn{7}{c}{\textbf{Waymo}}\\
\cmidrule(lr){1-7} \cmidrule(lr){8-14}
& \multicolumn{3}{c}{Scene Reconstruction} & \multicolumn{3}{c}{Novel-View Synthesis} & & \multicolumn{3}{c}{Scene Reconstruction} & \multicolumn{3}{c}{Novel-View Synthesis}\\
\cmidrule(lr){2-4} \cmidrule(lr){5-7} \cmidrule(lr){9-11} \cmidrule(lr){12-14}
Method & PSNR$\uparrow$ & SSIM$\uparrow$ & LPIPS$\downarrow$ & PSNR$\uparrow$ & SSIM$\uparrow$ & LPIPS$\downarrow$ & Method & PSNR$\uparrow$ & SSIM$\uparrow$ & LPIPS$\downarrow$ & PSNR$\uparrow$ & SSIM$\uparrow$ & LPIPS$\downarrow$\\
\midrule
\multicolumn{14}{@{}l}{\textit{Per-Scene Optimization Methods}}\\
Street Gaussians~\cite{streetgaussians} & 26.090 & 0.774 & 0.430 & 18.942 & 0.621 & 0.515 & Street Gaussians~\cite{streetgaussians} & 34.532 & 0.956 & 0.099 & 25.659 & 0.793 & 0.233\\
PVG~\cite{pvg} & 33.040 & 0.923 & 0.213 & 27.416 & 0.810 & 0.302 & PVG~\cite{pvg} & 35.571 & 0.951 & 0.121 & 26.984 & 0.800 & 0.252\\
DeformableGS~\cite{deformablegs} & 25.185 & 0.760 & 0.412 & 22.188 & 0.692 & 0.451 & DeformableGS~\cite{deformablegs} & 27.392 & 0.833 & 0.327 & 19.821 & 0.611 & 0.492\\
OmniRe~\cite{omnire} & 30.597 & 0.921 & 0.193 & 23.474 & 0.688 & 0.332 & OmniRe~\cite{omnire} & 31.829 & 0.936 & 0.119 & 25.061 & 0.765 & 0.232\\
\midrule
\multicolumn{14}{@{}l}{\textit{Feed-Forward Methods}}\\
DrivingForward~\cite{drivingforward} & 23.791 & 0.878 & 0.131 & 18.240 & 0.665 & 0.303 & STORM~\cite{storm} & 21.682 & 0.736 & 0.303 & 21.030 & 0.703 & 0.325\\
ReconDrive~\cite{recondrive} & \underline{33.295} & \underline{0.961} & \textbf{0.059} & \underline{23.986} & 0.730 & \underline{0.259} & StreetForward~\cite{streetforward} & \underline{25.959} & 0.787 & \underline{0.173} & \underline{24.511} & \underline{0.747} & \textbf{0.217}\\
DGGT~\cite{dggt} & 22.503 & 0.803 & 0.305 & 22.498 & \textbf{0.808} & 0.307 & DGGT~\cite{dggt} & 25.040 & \underline{0.815} & 0.204 & 23.552 & \textbf{0.772} & \underline{0.235}\\
\textbf{Ours} & \textbf{33.422} & \textbf{0.968} & \underline{0.068} & \textbf{25.705} & \underline{0.747} & \textbf{0.252} & \textbf{Ours}$^\dagger$ & \textbf{30.150} & \textbf{0.970} & \textbf{0.053} & \textbf{24.660} & 0.743 & 0.268\\
\bottomrule
\end{tabular}
\end{table*}

\subsection{Main Results}
\label{sec:nvs}

\paragraph{Novel-View Synthesis.}
Table~\ref{tab:nvs} summarizes the quantitative comparisons on nuScenes and Waymo, where \method{} achieves state-of-the-art feed-forward performance across both scene reconstruction and novel-view synthesis.  For novel-view synthesis on nuScenes, \method{} achieves the best PSNR (25.705\,dB) and LPIPS (0.252) among feed-forward models, outperforming the strongest feed-forward baseline ReconDrive by $+1.72$\,dB in PSNR and even surpassing several per-scene optimization methods (Street Gaussians, DeformableGS, and OmniRe) without test-time optimization. We attribute this gain to coupling \gthreeh's temporally coherent 4D geometry with \obsrad's consistency-gated residual blending, which effectively bypasses the appearance bottleneck of pure SH regression. Notably, this advantage generalizes to Waymo under challenging \emph{zero-shot cross-rig transfer} ($6\rightarrow5$ cameras without fine-tuning): despite cross-sensor domain shifts affecting feature-level perceptual metrics (LPIPS), \method{} achieves 24.660\,dB in PSNR, outperforming all in-domain feed-forward baselines trained directly on Waymo (StreetForward, DGGT, and STORM). On the 3-camera front subset where denser inter-camera overlap further facilitates cross-view consistency verification, our zero-shot NVS PSNR rises to 25.140\,dB.

\paragraph{Scene Reconstruction.}
At observed context views, \method{} delivers state-of-the-art reconstruction fidelity across both benchmarks. On nuScenes, our approach achieves the highest PSNR (33.422\,dB) and SSIM (0.968) across both feed-forward and per-scene optimization categories, outperforming ReconDrive while maintaining competitive perceptual quality. On Waymo, because source contribution replacement directly injects observed high-frequency signals weighted by accumulated source opacity $a$, \method{} is largely agnostic to cross-dataset appearance shifts. Consequently, our zero-shot model surpasses the strongest in-domain feed-forward baseline (StreetForward) by $+4.19$\,dB in 5-camera PSNR (30.150\,dB, and 30.700\,dB on the 3-camera front subset), while achieving structural and perceptual fidelity (0.970 SSIM and 0.053 LPIPS) that exceeds even per-scene optimized PVG and Street Gaussians.

\begin{figure*}[t]
\centering
\includegraphics[width=\textwidth]{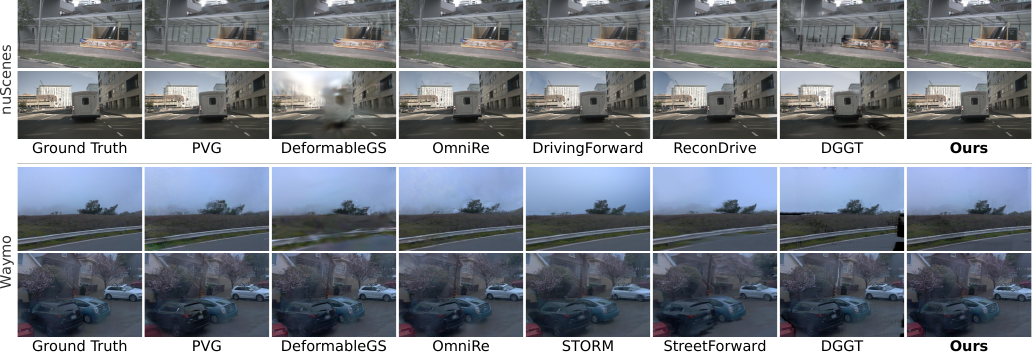}
\caption{Qualitative comparison of novel-view synthesis on nuScenes (top two rows) and Waymo (bottom two rows).}
\label{fig:nvs}
\vspace{-0.5cm}
\end{figure*}

\paragraph{Qualitative Analysis.}
Figure~\ref{fig:nvs} visually corroborates these quantitative gains. Across both tasks, ReconDrive blurs high-frequency road markings, building facades, and vehicle silhouettes due to the information bottleneck of regressing appearance purely into low-order SH coefficients. In contrast, \method{} preserves crisp structural boundaries and fine surface textures (e.g., brick patterns and vehicle rear details), demonstrating the effectiveness of combining geometry-grounded Gaussian prediction with consistency-aware observation refinement.

\subsection{Ablation and Efficiency Analysis}
\label{sec:ablation}

\begin{table*}[t]
\centering\small
\caption{\textbf{Component-wise ablation on the nuScenes validation set ($280\times518$).} $R_{0.1}$ and $R_{0.5}$ denote the percentage of novel views degrading by $>0.1$\,dB and $>0.5$\,dB relative to the \gthreeh{}-only base model. Note that consistency gating specifically governs cross-view transport in NVS, leaving in-view scene reconstruction invariant across gating variants.}
\label{tab:transport}
\setlength{\tabcolsep}{6.0pt}
\begin{tabular}{l ccc ccccc}
\toprule
& \multicolumn{3}{c}{\textbf{Scene Reconstruction}} & \multicolumn{5}{c}{\textbf{Novel-View Synthesis}}\\
\cmidrule(lr){2-4}\cmidrule(lr){5-9}
Configuration & PSNR\,$\uparrow$ & SSIM\,$\uparrow$ & LPIPS\,$\downarrow$ & PSNR\,$\uparrow$ & SSIM\,$\uparrow$ & LPIPS\,$\downarrow$ & $R_{0.1}$\,(\%)$\downarrow$ & $R_{0.5}$\,(\%)$\downarrow$\\
\midrule
\gthreeh{} only (w/o \obsrad{}) & 31.60 & 0.918 & 0.152 & 24.94 & 0.736 & 0.286 & --- & ---\\
+ \obsrad{} (w/o Consistency Gate / Naive) & \textbf{33.42} & \textbf{0.968} & \textbf{0.068} & \textbf{25.82} & 0.746 & 0.258 & 28.20 & 11.89\\
+ \obsrad{} (w/o Depth Occlusion Gate) & \textbf{33.42} & \textbf{0.968} & \textbf{0.068} & 25.65 & \textbf{0.747} & 0.256 & 24.38 & 7.20\\
\textbf{+ Full \obsrad{} (Ours)} & \textbf{33.42} & \textbf{0.968} & \textbf{0.068} & 25.71 & \textbf{0.747} & \textbf{0.252} & \textbf{17.79} & \textbf{3.00}\\
\bottomrule
\end{tabular}
\vspace{-0.3cm}
\end{table*}

\begin{figure*}[t]
\centering
\includegraphics[width=0.9\textwidth]{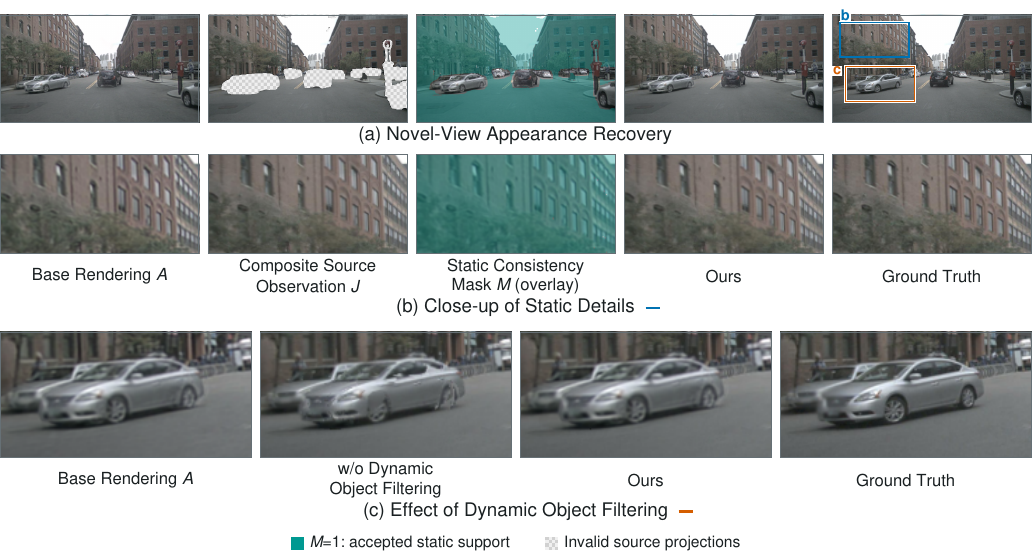}
\vspace{-0.2cm}
% \caption{\textbf{Visualizing the \obsrad{} recovery mechanism on a withheld nuScenes novel view.}
% \textbf{(a)} Full pipeline progression: base rendering $A$, composite reprojected observation $J$ (checkerboard marks out-of-View projections), accepted support mask $M$ (teal), final prediction (Ours), and Ground Truth.
% \textbf{(b)} Close-up of static regions showing sharp high-frequency texture recovery within the accepted support.
% \textbf{(c)} Dynamic object filtering ablation: disabling dynamic protection induces cross-time ghosting on the moving vehicle, whereas \obsrad{} rejects invalid dynamic transfers and cleanly falls back to the base rendering.}
\caption{\textbf{Visualizing the \obsrad{} appearance recovery mechanism on nuScenes novel view.}
\textbf{(a)} Given the base rendering $A$ and warped source observation $J$, \obsrad{} selectively blends verified static pixels ($M=1$, teal) to produce a sharp final prediction.
\textbf{(b)} Static close-up (blue box): \obsrad{} restores fine facade details that are blurred in $A$.
\textbf{(c)} Dynamic close-up (orange box): disabling dynamic filtering causes ghosting on the moving car, whereas \obsrad{} cleanly falls back to $A$.}
\label{fig:appearance_support}
\vspace{-0.2cm}
\end{figure*}

\paragraph{Effect of Core Components.}
Table~\ref{tab:transport} isolates the contributions of our two core modules. Even without query-time radiance refinement, our geometry-grounded base model (\gthreeh{} only) already achieves higher novel-view PSNR than the compared feed-forward baselines (cf.\ Table~\ref{tab:nvs}), confirming that anchoring Gaussian attributes to local tangent surfaces establishes a reliable 4D scaffold. Building upon this scaffold, \obsrad{} boosts seen-view reconstruction PSNR by $+1.82$\,dB (cutting LPIPS by over $55\%$, from $0.152$ to $0.068$) via direct in-view radiance anchoring, and improves NVS PSNR by $+0.77$\,dB (lowering LPIPS by $11.9\%$) via consistency-gated cross-view blending.
\paragraph{Consistency Gating and Blending Design.}
Cross-time appearance transport is prone to disocclusion tearing and motion ghosting, yet aggregate metrics like mean PSNR often mask such localized, view-specific failures. We therefore complement PSNR and LPIPS with view-degradation rates ($R_{0.1}, R_{0.5}$) in Table~\ref{tab:transport}, alongside visual diagnostics in Figure~\ref{fig:appearance_support}:
\begin{itemize}[leftmargin=*,nosep]

\item \textit{Consistency \& Support Checks:}
Naive blending—which keeps only basic projection bounds without consistency or dynamic gating—marginally inflates mean PSNR over our full model ($25.82$ vs.\ $25.71$\,dB) by unconditionally copying static pixels, but nearly quadruples the severe view-degradation rate ($R_{0.5}=11.89\%$ vs.\ $3.00\%$). Removing the depth-occlusion check similarly degrades $R_{0.5}$ to $7.20\%$. By enforcing full geometric and photometric checks, \obsrad{} achieves the best perceptual quality ($0.252$ LPIPS) while strictly bounding degradation risk.

\item \textit{Dynamic Object Filtering:}
As shown in Figure~\ref{fig:appearance_support}(c), disabling dynamic protection causes severe cross-time ghosting on moving vehicles. By rejecting inconsistent dynamic projections ($M=0$), \obsrad{} safely falls back to the 4D Gaussian base rendering in moving regions, preventing motion artifacts while preserving crisp object boundaries.

\item \textit{Selective Appearance Blending:}
Within the verified support ($M=1$), our default opacity-weighted blending injects high-frequency source textures into the base rendering while leaving rejected regions untouched. Figure~\ref{fig:appearance_support}(a,b) illustrates how this selective transport sharpens fine static structures (e.g., signage and building facades); see Appendix~\ref{app:exp_operators} for quantitative ablations against alternative blending operators.

\end{itemize}

\begin{table}[t]
\centering\small
\caption{\textbf{Orthogonal ablation of attribute head and \obsrad{}} under a short-schedule control setup (12 scenes, 2.5k steps, cf.\ full-schedule results in Table~\ref{tab:transport}).}
\label{tab:matched_head_recovery}
\setlength{\tabcolsep}{3.2pt}
\begin{tabular}{@{}llrrrr@{}}
\toprule
Head & \obsrad{} & PSNR\,$\uparrow$ & SSIM\,$\uparrow$ & LPIPS\,$\downarrow$ & RMSE\,$\downarrow$\\
\midrule
Conventional & Off & 23.642 & 0.7174 & 0.3202 & 7.579\\
Conventional & On  & 24.380 & 0.7126 & \textbf{0.2810} & 7.579\\
\cmidrule{1-6}
\gthreeh{} (Ours) & Off & 23.752 & 0.7123 & 0.3386 & \textbf{7.568}\\
\gthreeh{} (Ours) & On  & \textbf{24.468} & \textbf{0.7150} & 0.2825 & \textbf{7.568}\\
\bottomrule
\end{tabular}
\vspace{-0.5cm}
\end{table}

\paragraph{Head Parameterization $\times$ \obsrad{} Synergy.}
Table~\ref{tab:matched_head_recovery} compares a conventional unconstrained head against \gthreeh{} under a matched short-schedule setup (sharing the same backbone and initialization). Without \obsrad{}, unconstrained primitives can float off-surface to rapidly overfit early-stage textures (yielding slightly higher initial SSIM/LPIPS), whereas \gthreeh{} regularizes primitives onto local tangent surfaces to secure better depth RMSE and PSNR. Crucially, when query-time \obsrad{} is enabled (leaving depth RMSE unchanged), the unconstrained head suffers from depth-induced warping misalignments that \textit{degrade} structural similarity ($-0.0048$ SSIM). In contrast, \gthreeh{}'s coherent surface scaffold enables \obsrad{} to \textit{improve} SSIM ($+0.0027$) and drive a $43\%$ larger LPIPS reduction ($-0.0561$ vs.\ $-0.0392$), achieving the best overall quality.

\paragraph{Runtime and Memory Efficiency.}
\label{sec:efficiency}
Unlike neural refinement networks or per-scene optimization, parameter-free \obsrad{} introduces negligible overhead. On a single NVIDIA H800 GPU ($288\times512$), feed-forward 4D scene reconstruction ($\sim$1.77M Gaussians) takes $\sim$2.5\,s with $10.87$\,GB peak VRAM. During pure-PyTorch querying, enabling \obsrad{} adds only $13.67$\,ms in latency ($97.43\rightarrow 111.10$\,ms, $\sim$9\,FPS) and $221.5$\,MB for cached source buffers ($1.70\rightarrow 1.92$\,GB resident memory), incurring no additional peak VRAM overhead.

\section{Conclusion}
\vspace{-0.15cm}
We presented \method, a feed-forward 4D Gaussian framework for driving simulation that couples geometry-grounded primitive prediction with observation-guided appearance recovery. By anchoring Gaussians to local surface tangent frames and pixel footprints, \gthreeh{} constructs a geometrically coherent 4D scaffold from foundation-model priors. Building on this geometry, parameter-free \obsrad{} bypasses the primitive compression bottleneck at query time, selectively transporting high-frequency source details while remaining robust to occlusions and scene dynamics. Extensive experiments on nuScenes and Waymo demonstrate that \method{} sets a new state of the art in feed-forward rendering fidelity with negligible overhead.

\paragraph{Limitations and Future Work.}
Currently, our box-assisted constant-velocity model does not capture non-rigid articulation or complex acceleration. Future work will explore self-supervised 4D motion estimation to model more complex scene dynamics.

\section*{LLM Usage Statement}
OpenAI Codex and Google Gemini were used to assist with drafting and editing the manuscript, preparing the figures, looking up formatting requirements, inspecting research artifacts, and performing \LaTeX{} compilation checks. All technical claims and experimental results were provided and verified by the authors, who take responsibility for the final content.
% \section{Conclusion}
% We presented \method, a feed-forward 4D Gaussian reconstruction framework that unifies geometry-grounded primitive prediction with observation-guided appearance recovery for autonomous driving simulation. By parameterizing Gaussian scale, orientation, and opacity around local surface tangent frames and pixel footprints, our \gthreeh{} module constructs a structurally coherent 4D base scene from foundation-model priors. Complementing this geometric foundation, \obsrad{} bypasses the parameter-compression bottleneck at query time through parameter-free source contribution replacement and gated residual blending, selectively restoring high-frequency visual details while falling back to the base rendering where correspondences are occluded or dynamic. Extensive experiments on nuScenes and Waymo demonstrate that \method{} achieves state-of-the-art feed-forward rendering quality with minimal computational overhead.

% \paragraph{Limitations and Future Work.}
% Reliance on foundation-model depth makes \method{} vulnerable to severe depth errors or nighttime glare during source reprojection (Fig.~\ref{fig:appearance_support}, bottom). Furthermore, our box-assisted constant-velocity motion model does not capture non-rigid articulation or complex acceleration. Future work will investigate self-supervised 4D motion estimation, multi-interval temporal consistency, and learned uncertainty calibration.

{
    \small
    \bibliographystyle{ieeenat_fullname}
    \bibliography{main}
}

% \clearpage
% \setcounter{page}{1}
% \maketitlesupplementary

% \section{Rationale}
% \label{sec:rationale}
% % 
% Having the supplementary compiled together with the main paper means that:
% % 
% \begin{itemize}
% \item The supplementary can back-reference sections of the main paper, for example, we can refer to \cref{sec:intro};
% \item The main paper can forward reference sub-sections within the supplementary explicitly (e.g. referring to a particular experiment); 
% \item When submitted to arXiv, the supplementary will already included at the end of the paper.
% \end{itemize}
% % 
% To split the supplementary pages from the main paper, you can use \href{https://support.apple.com/en-ca/guide/preview/prvw11793/mac#:~:text=Delete%20a%20page%20from%20a,or%20choose%20Edit%20%3E%20Delete).}{Preview (on macOS)}, \href{https://www.adobe.com/acrobat/how-to/delete-pages-from-pdf.html#:~:text=Choose%20%E2%80%9CTools%E2%80%9D%20%3E%20%E2%80%9COrganize,or%20pages%20from%20the%20file.}{Adobe Acrobat} (on all OSs), as well as \href{https://superuser.com/questions/517986/is-it-possible-to-delete-some-pages-of-a-pdf-document}{command line tools}.

\ifwithsupplement
\clearpage
\setcounter{page}{1}
\maketitlesupplementary

% \appendix
% \setcounter{table}{0}
% \setcounter{figure}{0}
% \setcounter{equation}{0}
% \renewcommand{\thetable}{A\arabic{table}}
% \renewcommand{\thefigure}{A\arabic{figure}}
% \renewcommand{\theequation}{A\arabic{equation}}

\section{Implementation Details}
\label{app:exp_setup}

\subsection{Geometry-Grounded Gaussian Prediction}
We extract multi-view features and relative depth $D_\Omega$ using VGGT-$\Omega$~\cite{omega}. On nuScenes, metric depth (in meters) is obtained via $D=\operatorname{clip}(15.05\,D_\Omega,\,1.5,\,110.0)$ (calibrated offline once on the nuScenes training split and kept fixed across nuScenes and zero-shot Waymo evaluations), unprojecting the two six-camera endpoints at $288\times512$ resolution into ${\sim}1.77\text{M}$ Gaussian centers in the reference ego frame. For the \gthreeh{} decoder, we concatenate intra- and inter-frame features from backbone layers $\{4,11,17,23\}$ ($2048$ channels per level), fuse them through a four-scale dense prediction transformer (DPT) head ($256$ channels), and combine the output with local RGB cues to predict Gaussian attributes. We adopt degree-$4$ SH with the zero-order component anchored to the source RGB, alongside the bounded geometric parameterization in Sec.~\ref{sec:geometry_grounded_gaussian} ($\kappa=0.75$, $\eta=0.10$).

\subsection{Base Rendering and Observation-Guided Recovery}
To produce the base rendering $A_q$ (Sec.~\ref{sec:4d_generation}), our base renderer combines source-conditioned appearance refinement with candidate routing. A high-resolution residual branch takes the source RGB and its $5\times5$ high-pass component to predict SH residual logits, modeling view dependence through SH evaluation and target-conditioned routing. For intermediate queries on nuScenes, a convolutional router blends $15$ candidates ($3$ target composites and $12$ endpoint-camera renderings) using weights $(1-h)r_i+h s_i$, where the masked-softmax routing weights $r_i$ and support weights $s_i$ are balanced by a coverage-constrained hole gate $h$. Throughout rendering, the pipeline records camera-$z$ depth, opacity, routed-source opacity $w$, as well as the matched source's compositing weight $a$ and RGB contribution $B$ at observed views for Eq.~\eqref{eq:proposal}.

\paragraph{Multi-View Warping and Consistency Gating.}
Target pixels are unprojected using rendered depth and bilinearly sampled from the endpoint source cameras to obtain $J_0$ and $J_1$. A projection is marked valid ($v_k=1$) if both target and source opacities exceed $0.75$ and the source-camera depth satisfies $|(\mathbf{X}_s)_z-D_s(\mathbf{u}_s)|\leq1.0+0.05\,D_s(\mathbf{u}_s)$ (in meters), where $D_s$ is the source-rendered depth. When both endpoints are valid ($v_0=v_1=1$), we further enforce cross-endpoint photometric consistency for $M$ by requiring the mean absolute differences in both RGB and luminance gradients to be at most $0.15$. Otherwise, a single valid endpoint is retained directly.

\paragraph{Dynamic Object Filtering and Ablation Protocol.}
We segment dynamic regions using box-prompted SAM2~\cite{sam2} masks and propagate them via constant box velocities. Pixels overlapping dilated ($3\times3$) projected source masks or target dynamic masks are rejected ($M=0$), followed by $1$-pixel support erosion, whereas $M_e$ retains valid same-time dynamic pixels at observed views. In our gating ablations, the Naive and depth-ungated variants alter only intermediate queries (offsets $1$--$5$) while sharing the full endpoint recovery branch at observed views.

\subsection{Training Configuration}
Keeping the pretrained VGGT-$\Omega$ backbone frozen, we progressively train the \gthreeh{} model for $17,233$ iterations across consecutive stages: endpoint and temporal reconstruction ($5,000$ and $2,000$ steps), SH appearance and coverage modeling ($50$ and $2,000$ steps), high-resolution appearance refinement ($6,683$ steps), and target-view routing ($1,500$ steps). 

We use the AdamW optimizer (weight decay $10^{-2}$) with cosine annealing, setting the learning rate to $2\times10^{-5}$ for reconstruction and appearance, $3\times10^{-5}$ for coverage, and $2\times10^{-4}$ for routing. Beyond standard RGB ($0.8\mathcal{L}_1 + 0.2\mathcal{L}_{\mathrm{ssim}}$) and LPIPS ($0.05\mathcal{L}_{\mathrm{LPIPS}}$) supervision, we incorporate edge and high-frequency constraints for high-resolution appearance refinement, alongside structural and auxiliary regularization for routing. 

Training runs on $8$ NVIDIA Hopper GPUs with one multi-view sample per GPU, requiring ${\sim}11\,\mathrm{h}$ in total. At inference, \obsrad{} is applied directly to the frozen base model as a parameter-free, training-free module. For the controlled ablation in Table~\ref{tab:matched_head_recovery}, we use separate checkpoints independently trained on a $12$-scene subset of the nuScenes training split.

\section{Datasets and Evaluation Protocols}
\label{app:datasets_eval}

\subsection{Dataset Protocols}
\label{app:datasets_protocols}

\paragraph{Dataset Characteristics.}
We evaluate on two complementary driving benchmarks, nuScenes~\cite{nuscenes} and the Waymo Open Dataset~\cite{waymo}. The nuScenes dataset contains $1,000$ driving scenes of approximately $20\,\mathrm{s}$ each, collected in Boston and Singapore. The official training, validation, and test splits contain $700$, $150$, and $150$ scenes, respectively. It provides six surround-view cameras at $12\,\mathrm{Hz}$, together with LiDAR measurements, sensor calibration, ego-vehicle poses, and 3D object annotations. The Waymo Open Dataset provides approximately $20\,\mathrm{s}$ driving sequences recorded using five cameras at $10\,\mathrm{Hz}$. It also includes LiDAR measurements, calibrated camera parameters, ego-vehicle poses, and 3D bounding-box annotations.
From both datasets, our pipeline uses only calibrated RGB images, ego-vehicle poses, and tracked 3D bounding boxes during inference without LiDAR inputs.

\paragraph{nuScenes Protocol.}
We evaluate on $535$ six-camera segments across $14$ validation scenes (\texttt{0014}, \texttt{0018}, \texttt{0098}, \texttt{0100}, \texttt{0103}, \texttt{0270}, \texttt{0271}, \texttt{0278}, \texttt{0553}, \texttt{0558}, \texttt{0802}, \texttt{0906}, \texttt{0968}, and \texttt{1065}) at a $280\times518$ resolution. Context endpoints are spaced $6$ frames apart (${\approx}0.5\,\mathrm{s}$), where frame offset $0$ evaluates observed-view reconstruction ($3,210$ queries) and offsets $1$--$5$ evaluate temporal novel-view synthesis ($16,050$ queries).

\paragraph{Waymo Zero-Shot Protocol.}
To assess zero-shot cross-dataset generalization ($6{\rightarrow}5$ cameras), we directly evaluate our nuScenes-trained model on all $202$ official Waymo validation sequences without fine-tuning. Specifically, we sample 0.5-second windows with context endpoints five frames apart at $2\,\mathrm{Hz}$ from the $10\,\mathrm{Hz}$ sequences, using frames $0$ and $5$ as context inputs and frames $1$--$4$ as held-out NVS targets. All segments are evaluated at our native $288\times512$ resolution, and results are reported for both the full five-camera rig and the three-camera front subset.

\subsection{Evaluation Metrics and Scoring}
\label{app:image_quality}

\paragraph{Image-Quality Metrics.}
To complement the overview in the main text, we provide the formal definitions of our evaluation metrics for a rendered image $\widehat{I}$ and ground truth $I\in[0,1]^{H\times W\times3}$. Pixel fidelity is measured via $\operatorname{PSNR}(\widehat{I},I) = -10\log_{10}\operatorname{MSE}(\widehat{I},I)$, with $\operatorname{MSE}(\widehat{I},I) = \frac{1}{3HW}\sum_{h,w,c}(\widehat{I}_{hwc}-I_{hwc})^2$. Structural similarity (SSIM, spatially pooled over local windows $x,y$) and VGG-based perceptual discrepancy (LPIPS~\cite{lpips}) are computed as
\begin{equation}
\begin{aligned}
&\operatorname{SSIM}_{\mathrm{loc}}(x,y)\\
&\quad =
\frac{(2\mu_x\mu_y+C_1)(2\sigma_{xy}+C_2)}
     {(\mu_x^2+\mu_y^2+C_1)(\sigma_x^2+\sigma_y^2+C_2)},
\\[3pt]
&\operatorname{LPIPS}(\widehat{I},I)\\
&\quad =
\sum_{\ell}\frac{1}{H_\ell W_\ell}
\sum_{h,w,c}\theta_{\ell c}\Delta_{\ell hwc}^{2}.
\end{aligned}
\label{eq:app_ssim}
\end{equation}
where $\mu,\sigma^2,\sigma_{xy}$ denote local window statistics stabilized by $C_1,C_2>0$, and $\Delta_{\ell hwc} = \bar{\phi}_{\ell}(\widehat{I})_{hwc} - \bar{\phi}_{\ell}(I)_{hwc}$ is the difference of channel-normalized VGG activations at layer $\ell$ ($H_\ell\times W_\ell$) weighted by learned parameters $\theta_{\ell c}$.

\paragraph{Refinement Diagnostics.}
For query $q$ over the full image grid $\Omega_q$, the view-degradation rate (over $N$ intermediate queries) is given by
\begin{equation}
\begin{aligned}
R_\tau
=\frac{100}{N}\sum_{q=1}^{N}
  \mathbf{1}\!\left[d_q<-\tau\right].
\end{aligned}
\label{eq:app_coverage}
\end{equation}
where $d_q = \operatorname{PSNR}(\widehat{I}_q,I_q) - \operatorname{PSNR}(A_q,I_q)$ measures the PSNR gain over the base rendering $A_q$ (from the same checkpoint with \obsrad{} disabled).

\paragraph{Depth Diagnostic for the Matched-Head Study.}
For the controlled study in Table~\ref{tab:matched_head_recovery}, we evaluate rendered camera-$z$ depth at the native $288\times512$ resolution against ego-motion-compensated \texttt{LIDAR\_TOP} projections (retaining the nearest depth per pixel). Using a fixed reference mask of valid LiDAR projections within $[1.5, 110)\,\mathrm{m}$—independent of predicted opacity or recovery masks—we clip finite depth predictions to $[1.5, 110]\,\mathrm{m}$ and compute query-level RMSE, macro-averaged across the $14$ validation scenes.

\section{Additional Quantitative Analyses}
\label{app:additional_quant}
\subsection{Statistical Significance and Scene Reconstruction Breakdown}
\label{app:exp_paired}

\paragraph{Paired Bootstrap Significance.}
We quantify the uncertainty of scene-averaged gains via a paired scene-level bootstrap analysis ($10\text{k}$ resamples across the $14$ validation scenes). Across all $16,050$ novel-view queries, enabling \obsrad{} over the \gthreeh{} base rendering yields statistically significant improvements across all metrics: $+0.766\,\mathrm{dB}$ in PSNR ($95\%$ CI: $[+0.323, +1.255]$), $+0.0108$ in SSIM ($[+0.0029, +0.0174]$), and $-0.0336$ in LPIPS ($[-0.0404, -0.0259]$), with all confidence intervals strictly excluding zero.

\begin{table}[t]
\centering\small
\caption{\textbf{Scene reconstruction breakdown at observed context views} ($3,210$ queries on nuScenes at $280\times518$).}
\label{tab:app_exp_endpoints}
\setlength{\tabcolsep}{3pt}
\begin{tabular*}{\linewidth}{@{\extracolsep{\fill}}lccc@{}}
\toprule
Method Variant & PSNR\,$\uparrow$ & SSIM\,$\uparrow$ & LPIPS\,$\downarrow$\\
\midrule
\gthreeh{} only (w/o \obsrad{}) & 31.595 & 0.9181 & 0.1516\\
+ \obsrad{} (static mask $M$ only) & 33.363 & 0.9663 & 0.0699\\
\textbf{+ \obsrad{} (full observed mask $M_e$)} & \textbf{33.422} & \textbf{0.9678} & \textbf{0.0683}\\
\bottomrule
\end{tabular*}
\end{table}
\begin{figure*}[t]
\centering
\includegraphics[width=1\textwidth]{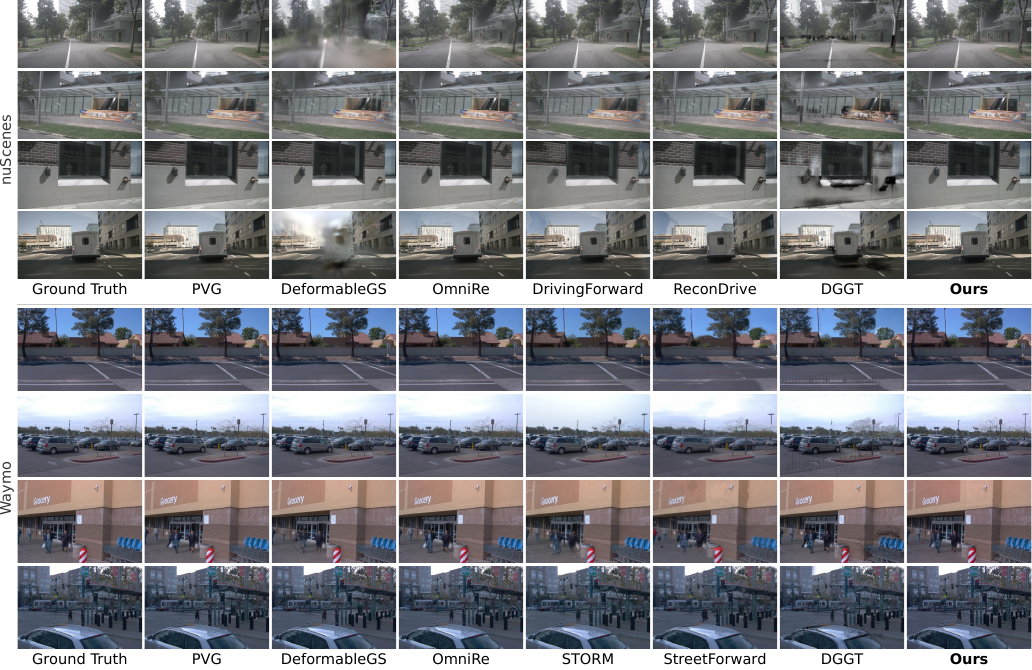}
\caption{\textbf{Additional qualitative results for novel-view synthesis on nuScenes and Waymo.} At withheld intermediate timestamps, \method{} synthesizes sharp static details and coherent moving objects while suppressing cross-time ghosting and occlusion artifacts.}
\label{fig:app_nuscenes_nvs}
\end{figure*}

\paragraph{Observed-View Reconstruction Breakdown.}
At observed input views, Table~\ref{tab:app_exp_endpoints} isolates static-only recovery ($M$) from the full observed-view mask ($M_e$, Eq.~\eqref{eq:proposal}). Applying the static mask $M$ already boosts whole-image PSNR by $+1.768\,\mathrm{dB}$ and reduces LPIPS by $0.0817$, while incorporating valid same-time dynamic pixels via $M_e$ brings a further gain of $+0.059\,\mathrm{dB}$ in PSNR and $0.0016$ in LPIPS.

\subsection{Comparison of Query-Time Blending Operators}
\label{app:exp_operators}
% Table~\ref{tab:app_exp_downside} compares three parameter-free blending operators on the $16,050$ novel-view queries under the same verified consistency mask $M$ ($78.65\%$ valid pixel coverage, narrowed from $92.03\%$ for the naive variant and $80.34\%$ without depth occlusion gating). While \textit{Full-Band Replacement} ($25.170\,\mathrm{dB}$) and \textit{High-Pass Residual Injection} using $H_0(X)=X-\operatorname{Box}_{3\times3}(X)$ ($25.336\,\mathrm{dB}$) both improve over the unrefined base rendering, our default \textit{Opacity-Weighted Residual Blending} (Eq.~\eqref{eq:temporal}) achieves the best overall fidelity ($25.705\,\mathrm{dB}$ PSNR, $+0.535\,\mathrm{dB}$ over full-band replacement).

Table~\ref{tab:app_exp_downside} compares three parameter-free query-time blending operators on the same nuScenes novel-view queries. All operators use the same base rendering and verified static mask $M$, allowing us to examine how different appearance updates affect rendering quality within the accepted regions. We compare our default opacity-weighted residual blending (Eq.~\eqref{eq:temporal}) with \textit{Full-Band Replacement} and \textit{High-Pass Residual Injection}. The former applies broadband appearance corrections, while the latter focuses on high-frequency corrections using $H_0(X)=X-\operatorname{Box}_{3\times3}(X)$. Both alternatives improve PSNR, SSIM, and LPIPS over the base rendering. Our default opacity-weighted blending achieves the highest PSNR and SSIM and the lowest LPIPS among the tested variants, with a PSNR gain of $0.535\,\mathrm{dB}$ over full-band replacement. These results support opacity-weighted blending for appearance recovery under the verified support mask.

\begin{table}[t]
\centering\footnotesize
\caption{\textbf{Comparison of query-time blending operators on novel views} ($16,050$ queries on nuScenes at $280\times518$ under the verified consistency mask $M$).}
\label{tab:app_exp_downside}
\setlength{\tabcolsep}{4pt}
\begin{tabular*}{\linewidth}{@{\extracolsep{\fill}}lccc@{}}
\toprule
Operator Variant & PSNR\,$\uparrow$ & SSIM\,$\uparrow$ & LPIPS\,$\downarrow$\\
\midrule
Base (w/o \obsrad{}) & 24.939 & 0.7363 & 0.2858\\
Full-Band Replacement & 25.170 & 0.7441 & 0.2592\\
High-Pass Residual & 25.336 & 0.7450 & 0.2589\\
\textbf{Opacity-Weighted (Ours)} & \textbf{25.705} & \textbf{0.7471} & \textbf{0.2523}\\
\bottomrule
\end{tabular*}
\end{table}

\begin{figure*}[t]
\centering
\includegraphics[width=1\textwidth]
{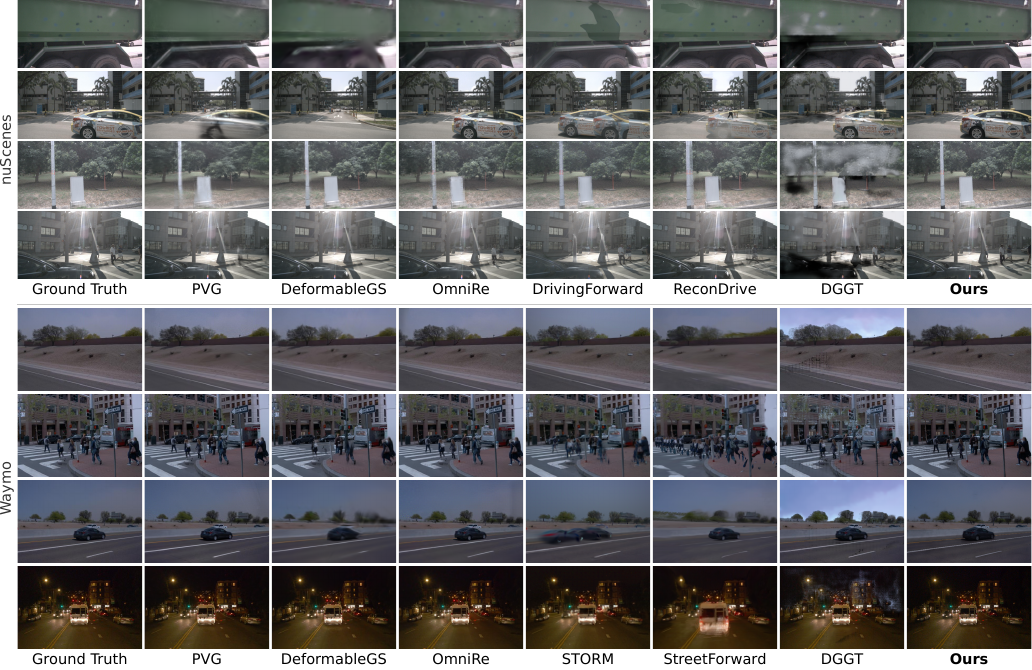}
\caption{\textbf{Qualitative results for scene reconstruction on nuScenes and Waymo.} At observed context views, \method{} faithfully recovers fine surface textures, road markings, and sharp vehicle boundaries without the blurring artifacts of pure SH regression.}
\label{fig:app_nuscenes_construction}
\end{figure*}

\subsection{Runtime and Memory Profiling}
\label{app:exp_cost}
We profile inference efficiency on a single NVIDIA H800 GPU at the native $288\times512$ resolution (${\sim}1.77\text{M}$ Gaussians), averaged over $50$ synchronized runs of a representative cached query. One-time scene construction—including source-mask preparation—takes ${\sim}2.5\,\mathrm{s}$. At query time, enabling \obsrad{} over the base rendering increases per-query latency by only $13.67\,\mathrm{ms}$ (from $97.43\pm3.75\,\mathrm{ms}$ to $111.10\pm1.91\,\mathrm{ms}$) and cached buffers by $221.5\,\mathrm{MB}$ (from $1700.5\,\mathrm{MB}$ to $1922.0\,\mathrm{MB}$), while leaving the full-pipeline peak GPU memory unchanged at $10.87\,\mathrm{GB}$.

\section{Additional Qualitative Results}
\label{app:qualitative}

Figure~\ref{fig:app_gate_examples} provides an additional qualitative comparison on an unseen intermediate timestamp from nuScenes, isolating the contribution of \obsrad{} over the 4D Gaussian base rendering $A$ (\gthreeh{} only).

\paragraph{High-Frequency Road-Marking Recovery.}
Because compressing complex surface appearance into low-dimensional Gaussian Spherical Harmonics acts as a spatial low-pass filter, the base rendering $A$ exhibits noticeably blurred boundaries along the yellow road markings and weathered asphalt. By leveraging query-time observation reuse within verified static regions, full \method{} bypasses this representational bottleneck and injects high-frequency source cues directly into the target view—restoring crisp paint contours and realistic surface textures that closely match the ground truth.

\begin{figure}[!htb]
\centering
\includegraphics[width=\linewidth]{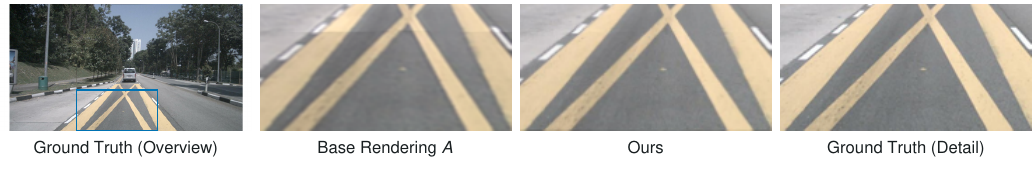}
\caption{\textbf{Additional qualitative ablation of \obsrad{}
on a withheld nuScenes novel view.}
From left to right: Ground Truth overview,
base rendering $A$ (\gthreeh{} only),
full \method{} (Ours), and Ground Truth close-up.
The blue box marks the shared crop.
Enabling \obsrad{} produces clearer road-marking boundaries.}
\label{fig:app_gate_examples}
\vspace{-0.5cm}
\end{figure}

\paragraph{Additional Temporal Novel-View Results.}
Figure~\ref{fig:app_nuscenes_nvs} presents additional qualitative
results for novel-view synthesis on nuScenes and Waymo datasets.
These examples complement the quantitative evaluation with
visual comparisons at target views excluded from the input context.

\paragraph{Scene Reconstruction Results.}
Figure~\ref{fig:app_nuscenes_construction} presents qualitative results for scene reconstruction on the nuScenes and Waymo datasets. These examples complement the quantitative evaluation with visual comparisons at observed context views, demonstrating that \method{} preserves sharp high-frequency textures and crisp structural boundaries without the blurring artifacts of pure SH regression.

\fi

\end{document}